\documentclass[10pt,twocolumn,letterpaper]{article}
\usepackage[pagenumbers]{cvpr}
\usepackage{colortbl}
\usepackage{makecell}
\usepackage{microtype}
\usepackage{dblfloatfix}

\definecolor{cvprblue}{rgb}{0.21,0.49,0.74}
\usepackage[breaklinks,colorlinks,allcolors=cvprblue]{hyperref}
\hypersetup{
  pdftitle={ShadowFiend: HDR Lighting Tokens for Shadow-Consistent Vehicle Insertion in Driving Videos},
  pdfauthor={Yuhan Ai, Rui Huang, Yaqi Chen, Xizhe Zhang, Yiyuan Liang, Yang Xiao, Honglin Li, Tao Chen, Zhennan Wu, Ziteng Cui}
}
\title{ShadowFiend: HDR Lighting Tokens for Shadow-Consistent\\Vehicle Insertion in Driving Videos}
\author{
  Yuhan Ai$^{1}$\quad Rui Huang$^{2}$\quad Yaqi Chen$^{3}$\quad Xizhe Zhang$^{1}$\quad Yiyuan Liang$^{2}$\\[2pt]
  Yang Xiao$^{2}$\quad Honglin Li$^{1}$\quad Tao Chen$^{1}$\quad Zhennan Wu$^{1,2,\dagger}$\quad Ziteng Cui$^{4,*}$\\[6pt]
  {\small $^{1}$Dongfeng Motor Corporation Research \& Development Institute, Wuhan 430058, China}\\[-3pt]
  {\small $^{2}$School of Artificial Intelligence and Automation,}\\[-3pt]
  {\small Huazhong University of Science and Technology, Wuhan 430074, China}\\[-3pt]
  {\small $^{3}$University of Science and Technology Beijing, Beijing 100083, China}\\[-3pt]
  {\small $^{4}$The Hong Kong University of Science and Technology (Guangzhou), Guangzhou 511453, China}\\[1pt]
  {\small $^{*}$Corresponding author\qquad $^{\dagger}$Project lead}
}

\definecolor{cvprBestResult}{HTML}{FFCCCC}
\definecolor{cvprSecondResult}{HTML}{FFFBD6}
\begin{document}
\maketitle
\suppressfloats[t]
\begin{figure}[t]
  \centering
  \includegraphics[width=\linewidth]{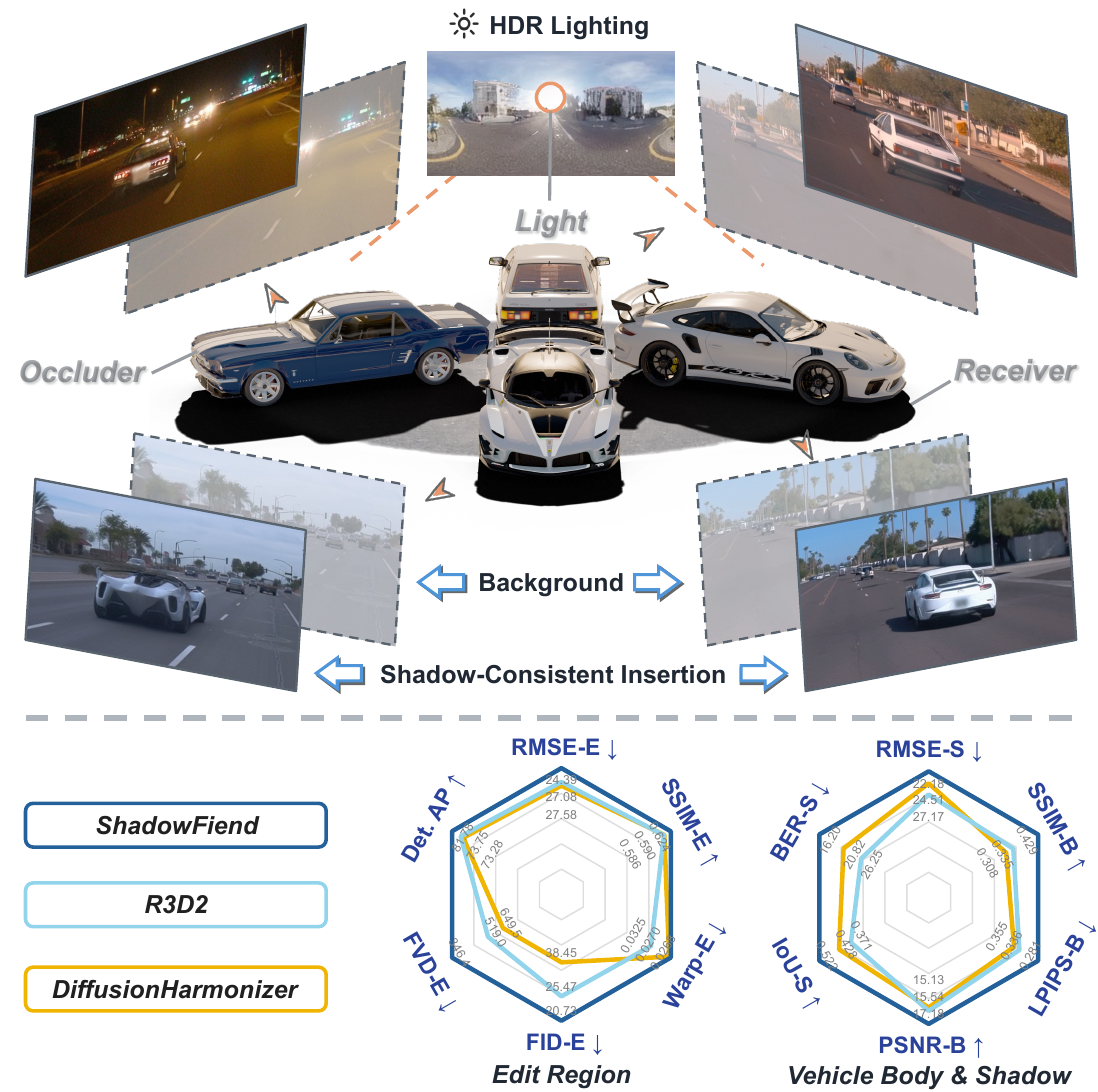}
  \caption{\textit{\textbf{Top:}} ShadowFiend inserts vehicles into driving videos with shading and cast shadows that follow the scene's HDR lighting. \textit{\textbf{Bottom:}} ShadowFiend outperforms state-of-the-art (SOTA) methods on both edited-region and vehicle-body/shadow metrics.}
  \label{fig:teaser}
\end{figure}
\begin{abstract}

Inserting vehicles into real driving videos offers a controllable way to create test scenarios, yet an inserted vehicle looks real only if it is lit like its surroundings and casts a shadow that agrees with the scene. A cast shadow is determined by three factors: the light, the occluder, and the surface that receives it. A video generation model already observes the receiving surface in the source video, and a reconstructed 3D asset supplies the occluder, but the light is never given explicitly. We present \textbf{ShadowFiend}, which supplies this missing factor. Given a vehicle rendered into the scene along a 3D trajectory, ShadowFiend conditions a video diffusion model on HDR lighting tokens estimated from the video, so that the vehicle is shaded and casts shadows as the scene's light dictates. We learn this from pairs of re-inserted vehicles, which lack shadows, and the corresponding real footage, while preserving the identity of the inserted vehicle. We further introduce \textbf{ShadowFiend-Bench} for evaluating lighting and shadow harmonization in driving videos across sunny, cloudy, and nighttime conditions. ShadowFiend outperforms seven baselines in vehicle appearance and cast-shadow quality, and its edited videos yield the highest downstream detection accuracy. We would release our source code.
\end{abstract}

\section{Introduction}

  Under the setting sun, a car emerging from behind a truck often announces itself by its shadow before its body comes into view. Shadows anchor objects to the ground and reveal where they are and how they move~\cite{kersten1996illusory}; they also record where the light comes from~\cite{sato2003illumination}. Insert a car into a real driving video without a shadow, or with one that points the wrong way or flickers from frame to frame, and a human notices at once. \textit{Does a perception model? If it reacts differently, are we evaluating the algorithm, or the artifact?}

  This question matters because driving systems increasingly rely on synthetic data for testing and training. Both perception models and end-to-end planners~\cite{hu2023uniad,jiang2023vad} must be exercised on safety-critical long-tail scenarios that on-road testing cannot safely cover~\cite{ljungbergh2024neuroncap}, while CG simulators such as CARLA~\cite{dosovitskiy2017carla} suffer from a domain gap to real sensor data. Inserting vehicles into real driving videos combines realism with controllability, but only if the inserted vehicles are lit like the scene and cast the shadows it implies.

  Two lines of work have pursued this goal. Methods based on reconstruction build digital twins from real driving logs with NeRF or 3DGS~\cite{yang2023unisim,tonderski2024neurad,yan2024streetgaussians,chen2025omnire} and support closed-loop evaluation~\cite{ljungbergh2024neuroncap,zhou2026hugsim}, but they essentially replay the captured participants. Extensions that edit these reconstructions~\cite{wei2024chatsim,xiong2026drivinggaussianpp,cao2026assetharvester} can insert new assets, yet rendering degrades when the ego vehicle deviates from the recorded trajectory~\cite{li2026spvc}, and inserted assets often lack shading and shadows consistent with the scene~\cite{ljungbergh2025r3d2,zhang2026diffusionharmonizer}. Generative video editing methods instead insert vehicles directly with diffusion models conditioned on reference images and 3D boxes~\cite{singh2024genmm,liang2025driveeditor}, further strengthened by 3D priors~\cite{li2026g2editor,wu2026receditdrive,jiang2026driveweaver} or extended to multi-view and multimodal editing~\cite{zhu2025scenecrafter,lu2025multieditor}, although single-reference approaches still suffer from self-occlusion artifacts~\cite{jiang2026driveweaver}. These generative methods mainly focus on \emph{where} a vehicle is placed and \emph{what} it looks like; how it is lit is typically learned implicitly from the surrounding context, rather than from an explicit representation of the scene illumination.

  Both generative families, however, share one limitation: the scene illumination is never given to the model, which must infer it implicitly from the pixels. Physics-based inverse rendering~\cite{sato2003illumination,liang2024dipir,liu2026brdfusion} makes the light explicit, but is ill-posed and limited in generality. Evaluation shows a similar gap: existing benchmarks measure either downstream driving performance in reconstructed scenes~\cite{ljungbergh2024neuroncap,zhou2026hugsim} or the overall visual quality of edits~\cite{li2026spvc,wang2026horizonforge}, and rarely assess cast shadows directly against real references. In short, existing methods can put a car in the right place, but leave the model to guess where its shadow should fall, and rarely check whether it did.

Yet the light is what largely determines where a shadow falls. A cast shadow depends on the light, the occluder, and the surface that receives it~\cite{sato2003illumination}, and a render-then-repair pipeline already provides the latter two, through the rendered asset and the source video. We therefore propose \textbf{ShadowFiend}, which gives the light to the model explicitly. ShadowFiend reconstructs a textured 3D asset from an appearance reference and renders it into a driving video along a 3D box trajectory; a video diffusion model built on Wan2.1-VACE-14B~\cite{wan2025,jiang2025vace} then harmonizes the composite, conditioned on HDR lighting tokens estimated from the source video, so that the vehicle's shading and cast shadow follow the scene's light. Following~\cite{wang2025mirage,zhang2026diffusionharmonizer}, we train on pairs of re-inserted vehicles without shadows and the corresponding real footage, and add an identity loss that keeps the inserted vehicle unchanged. We further construct \textbf{ShadowFiend-Bench}, which covers sunny, cloudy, and nighttime conditions as well as turning and multi-vehicle scenarios, to evaluate lighting and shadow harmonization in driving videos. Finally, we assess distributional fidelity with a downstream vehicle-detection evaluation on the edited videos. Our contributions are:
\begin{itemize}
  \item We propose \textbf{ShadowFiend}, which gives the scene light to a render-then-repair pipeline explicitly: a video diffusion model conditioned on HDR lighting tokens shades inserted vehicles and synthesizes their cast shadows consistently with the scene's light.
  \item We construct \textbf{ShadowFiend-Bench}, comprising 613 clips from 180 Waymo scenes with 577 reconstructed vehicle assets, with manually reviewed shadow references for evaluating cast shadows directly.
  \item Our method outperforms 7 state-of-the-art (SOTA) baselines on edited-region, vehicle-body, and cast-shadow metrics, and its edited videos yield the highest accuracy in a downstream vehicle-detection evaluation.
\end{itemize}

\begin{figure*}[!t]
  \centering
  \includegraphics[width=\textwidth]{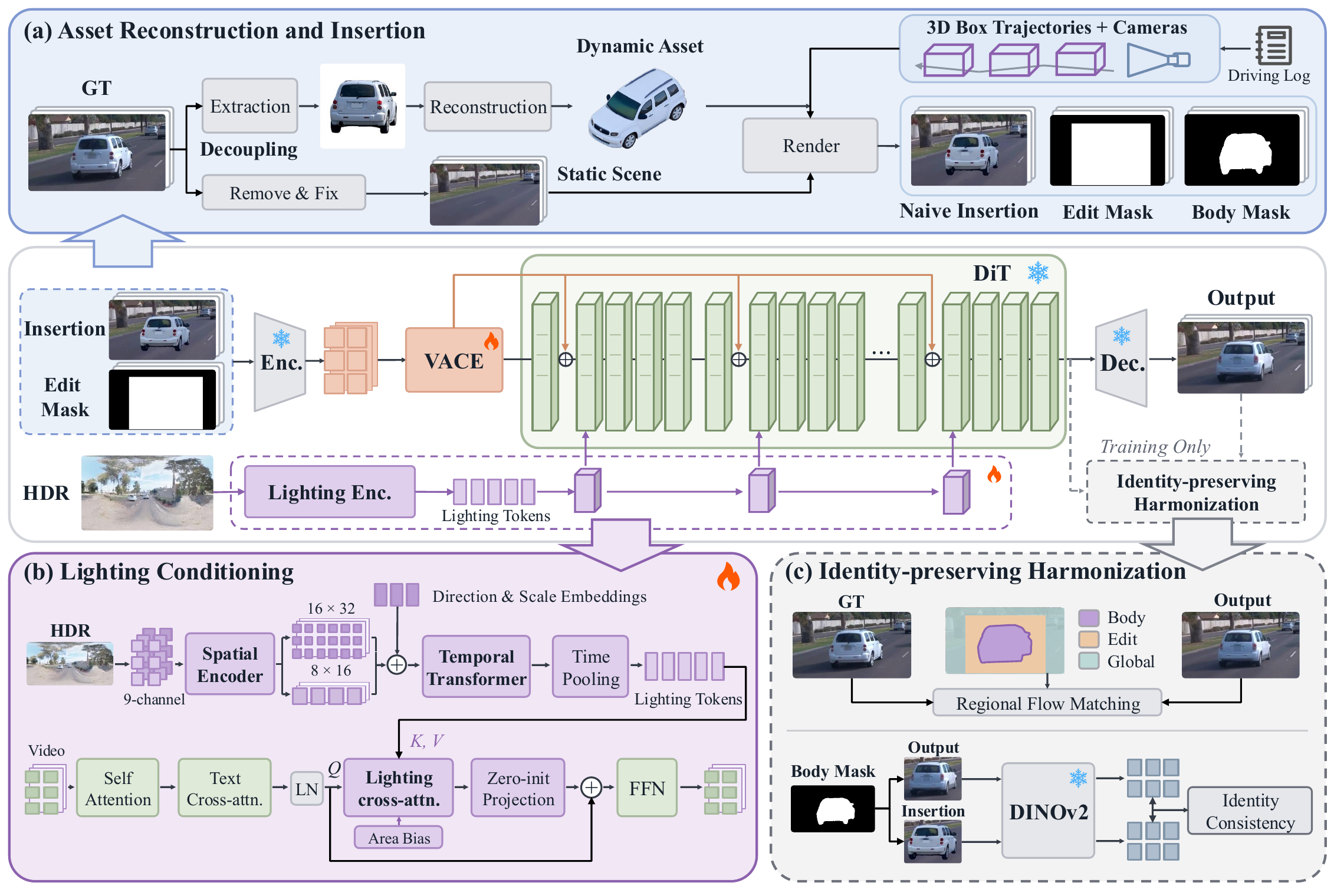}
  \caption{\textbf{Overview of the ShadowFiend framework.}
Given a naive insertion video and its edit mask produced by \textbf{(a) Asset Reconstruction and Insertion} (Sec.~\ref{sec:asset_registration}), we encode them as visual conditions.
Global lighting from the source video is represented as HDR maps and converted into directional lighting tokens by \textbf{(b) Lighting Conditioning} (Sec.~\ref{sec:global_illumination}); the two conditions jointly guide latent denoising.
During training, \textbf{(c) Identity-Preserving Harmonization} (Sec.~\ref{sec:region_identity}) supervises scene appearance and asset identity by combining a regional flow-matching loss with DINOv2 feature supervision.
The denoised latents are decoded into an output video with harmonized vehicle appearance and cast shadows.}
  \label{fig:method}
\end{figure*}

\section{Related Work}
\subsection{Driving Scene Editing}
To create controllable driving scenarios, CG simulators such as CARLA~\cite{dosovitskiy2017carla} offer full control but suffer from a domain gap to real sensor data. Reconstruction-based methods~\cite{yang2023unisim,tonderski2024neurad,yan2024streetgaussians,chen2025omnire} instead build digital twins from driving logs, and later work adds asset insertion, object manipulation, and asset extraction~\cite{wei2024chatsim,xiong2026drivinggaussianpp,cao2026assetharvester}; ChatSim~\cite{wei2024chatsim}, for example, inserts external assets into reconstructed scenes through collaborative LLM agents. Generative approaches either synthesize whole scenes from layouts~\cite{gao2024magicdrive,wen2024panacea,ren2025cosmosdrivedreams}, which lack pixel-level correspondence with source video, or edit local targets conditioned on reference images and 3D boxes~\cite{singh2024genmm,liang2025driveeditor}, strengthened by 3D Gaussians, reconstruction priors, or point clouds~\cite{li2026g2editor,wu2026receditdrive,jiang2026driveweaver} and extended to multi-view, multimodal, and joint object--ego editing~\cite{zhu2025scenecrafter,lu2025multieditor,liang2026scenedirector,wang2026horizonforge,he2026langdrivectrl,dobre2025scpainter}. DriveWeaver~\cite{jiang2026driveweaver}, for example, generates the inserted vehicle by video inpainting conditioned on its point cloud. These methods mainly address where a vehicle is placed and what it looks like, while its lighting is learned implicitly from context. ShadowFiend instead fixes the vehicle's geometry and appearance by rendering a reconstructed asset, and focuses on its shading and cast shadow under an explicit representation of the light.

  \subsection{Lighting and Shadow Synthesis}

Realistic insertion requires both the shading of an object and the shadow it casts. Classical image-based methods measure or recover scene illumination to render virtual objects with consistent shadows~\cite{sato1999acquiring,sato2003illumination}. Generative priors now estimate environment lighting from images and videos~\cite{phongthawee2024diffusionlight,liang2025luxdit}, relight objects and videos under given illumination~\cite{zhang2025iclight,jin2024neuralgaffer,zeng2024dilightnet,zhou2025lightavideo,he2025unirelight}, and synthesize cast shadows for composited objects~\cite{hong2022sgrnet,liu2024sgdiffusion,zhao2025gpsdiffusion,ahmed2026multishadow}. Other work models object effects jointly~\cite{winter2024objectdrop,yu2025objectmover,fortierchouinard2024spotlight} or combines inverse and forward rendering to ground lighting physically~\cite{zeng2024rgbx,liang2025diffusionrenderer,wang2023fegr,lin2025urbanir,liang2024dipir,liu2026brdfusion}. Most of these methods, however, target single images, single objects, or static scenes, and cast-shadow generation remains largely image-based. ShadowFiend brings explicit lighting into video harmonization: it conditions on HDR environment maps estimated by LuxDiT~\cite{liang2025luxdit}, so that a moving vehicle's shading and shadow follow the scene's light.

  \subsection{Render-then-Repair Insertion}

Closest to ours, render-then-repair methods place a 3D vehicle asset with explicit pose and let a generative model restore realism. R3D2~\cite{ljungbergh2025r3d2} adds lighting and shadows frame by frame with one-step diffusion, Mirage~\cite{wang2025mirage} and DiffusionHarmonizer~\cite{zhang2026diffusionharmonizer} improve temporal coherence with video or temporally conditioned diffusion, and SymDrive~\cite{liu2025symdrive} harmonizes vehicles through context-aware inpainting. All of them, however, infer the scene illumination implicitly from the composite, and they rarely evaluate cast shadows against real references. ShadowFiend follows this paradigm but conditions the harmonizer on HDR lighting tokens estimated from the source video, and evaluates cast shadows directly against manually reviewed references.

\section{Method}
\label{sec:method}

Given a driving video, the 3D box trajectory of a target vehicle, and an appearance reference, \textbf{ShadowFiend} inserts the vehicle with shading and cast shadows consistent with the scene. The rendered asset supplies the occluder and the source video supplies the receiving surface, while the light is given to the model explicitly. Sec.~\ref{sec:preliminaries} introduces the backbone and the overall framework,
and Secs.~\ref{sec:asset_registration}--\ref{sec:region_identity} detail its three components.

\subsection{Overview}
\label{sec:preliminaries}

As shown in Fig.~\ref{fig:method}, ShadowFiend builds on Wan2.1-VACE-14B~\cite{wan2025,jiang2025vace}. Wan2.1 generates videos in the latent space of a 3D causal VAE with a text-conditioned diffusion Transformer (DiT)~\cite{Peebles2022DiT} trained by flow matching, and VACE adds video conditioning by encoding context frames and a binary edit mask into tokens that a context adapter injects into the frozen DiT as additive residuals. On top of this backbone, ShadowFiend has three components.
\textbf{\textit{(i) Asset reconstruction and insertion.}} We reconstruct vehicle assets with Hunyuan3D~\cite{tencent2025hunyuan3d25} and render them along prescribed 3D box trajectories into vehicle-free backgrounds, yielding a registered video $R$ and an edit mask $M$; during training, $R$ is paired with the original video $Y$.
\textbf{\textit{(ii) Lighting conditioning.}} LuxDiT~\cite{liang2025luxdit} estimates per-frame $360^\circ$ HDR environment maps $\mathcal H$ from the source video, and our lighting encoder converts them into directional tokens that condition the DiT through cross-attention, alongside the VACE conditions from $(R,M)$.
\textbf{\textit{(iii) Identity-preserving harmonization.}} A regional flow-matching loss $\mathcal L_{\mathrm{reg}}$ against $Y$ supervises the scene appearance, and an identity loss $\mathcal L_{\mathrm{id}}$ on frozen DINOv2 features keeps each generated vehicle consistent with its rendering in $R$.
Components (i) and (ii) supply the occluder and the light, and (iii) learns how they appear on the receiving surface.

\subsection{Asset Reconstruction and Insertion}
\label{sec:asset_registration}

We first construct paired data from Waymo dataset~\cite{sun2020waymo} (Fig.~\ref{fig:method}(a)). For each selected vehicle in a source video $Y$, we extract and restore an appearance reference, reconstruct a textured mesh with Hunyuan3D, and remove the vehicle by VACE inpainting to obtain a background video $Y^{\mathrm{bg}}$. Each mesh is aligned to the vehicle coordinate system, scaled to the annotated 3D box, and placed along the tracked trajectory; we further refine its position and scale by matching its projected outline to the foreground mask, and smooth the trajectory for consistent placement across frames. We render the aligned assets in Blender with the calibrated cameras and composite them onto $Y^{\mathrm{bg}}$ to obtain the registered video $R$. $R$ and $Y$ form a training pair with matching camera views and vehicle motion, and $Y$ supervises scene appearance and shadows. Since a reconstructed vehicle may differ from the original in shape and texture, we use the inserted asset as the identity reference. For insertion into a new scene, the same reconstruction and rendering process runs along user-specified trajectories.

\subsection{Lighting Conditioning}
\label{sec:global_illumination}

We encode the estimated HDR sequence $\mathcal H$ into directional lighting tokens to guide vehicle shading and cast-shadow generation as illustrated in Fig.~\ref{fig:method}(b).
For each environment map $H_n$ at frame $n$, we form the nine-channel input
$A_n$ by three-channel representations of LDR colors, log-domain HDR intensities, and incident lighting directions:
\begin{equation}
A_n=\operatorname{Concat}\!\left[
\frac{H_n}{1+H_n},\;
\frac{\log(1+H_n)}{\log(1+\kappa)},\;D\right],
\label{eq:hdr_representation}
\end{equation}
where $D$ stores pixelwise unit directions and $\kappa>0$ is a fixed radiance reference.

A spatial encoder extracts two feature scales with horizontal circular padding across the panorama seam.
After adding direction and scale embeddings, a temporal Transformer aggregates information across frames at corresponding panorama locations.
We use temporal pooling to align the resulting lighting tokens with the VAE's latent frames.
At selected DiT layers, video queries attend to lighting tokens from the same latent frame.
To account for unequal solid angles in the panorama, we introduce an area bias $b$ into cross-attention.
Each attention head returns the lighting feature $O$ as
\begin{equation}
O=\operatorname{softmax}\!\left(
\frac{QK^\top}{\sqrt{d}}+b^\top\right)V,
\label{eq:lighting_attention}
\end{equation}
where $Q$ projects normalized video features, $K,V$ project lighting tokens, and $d$ is the head dimension.
The bias $b$ encodes the solid angle represented by each lighting token as a log-area prior. It assigns equal total prior weight to both scales, which compensates for the overrepresentation of polar regions in the panorama.
We concatenate the head outputs and add them residually through a zero-initialized projection before the feed-forward block. More details are described in the Supplement.

\begin{table*}[t]
  \centering
  \small
  \setlength{\tabcolsep}{6pt}

  \caption{\textbf{Quantitative evaluation on edited (E) and full-frame (G) regions.} Our method produces more realistic visual distributions (lower FID/FVD) and more faithful harmonization (lower RMSE-E and higher SSIM-E). It also achieves strong temporal consistency (lower Warp-E) with only a marginal gap to SPVC.}

  \label{tab:overall_results}
  \begin{tabular*}{\textwidth}{@{\extracolsep{\fill}}lccccc@{}}
    \toprule
    Method & RMSE-E/G $\downarrow$ & SSIM-E/G $\uparrow$ & Warp-E/G $\downarrow$ & FID-E/G $\downarrow$ & FVD-E/G $\downarrow$ \\
    \midrule
    Naive Insertion & 30.10 / \colorbox{cvprBestResult}{\textbf{11.88}} & 0.565 / \colorbox{cvprBestResult}{\textbf{0.836}} & 0.0309 / \colorbox{cvprSecondResult}{0.0177} & 39.82 / 21.24 & 793.2 / 262.6 \\
    Difix~\cite{wu2025difix3d} & 30.96 / 14.18 & 0.544 / 0.798 & 0.0375 / 0.0230 & 34.47 / 22.75 & 719.0 / 330.5 \\
    R3D2~\cite{ljungbergh2025r3d2} & \colorbox{cvprSecondResult}{27.08} / 12.34 & 0.586 / 0.816 & 0.0325 / 0.0180 & \colorbox{cvprSecondResult}{25.47} / \colorbox{cvprSecondResult}{19.60} & \colorbox{cvprSecondResult}{519.0} / \colorbox{cvprSecondResult}{243.1} \\
    DiffusionHarmonizer~\cite{zhang2026diffusionharmonizer} & 27.58 / \colorbox{cvprSecondResult}{11.89} & \colorbox{cvprSecondResult}{0.590} / 0.823 & 0.0270 / \colorbox{cvprBestResult}{\textbf{0.0161}} & 38.45 / 25.18 & 649.5 / 265.5 \\
    DiffusionRenderer~\cite{liang2025diffusionrenderer} & 41.73 / 40.09 & 0.470 / 0.669 & 0.0273 / 0.0183 & 49.75 / 40.51 & 798.1 / 608.7 \\
    GPS-Diffusion~\cite{zhao2025gpsdiffusion} & 29.31 / 11.97 & 0.563 / \colorbox{cvprSecondResult}{0.830} & 0.0325 / 0.0181 & 36.78 / 20.97 & 656.8 / 245.6 \\
    SPVC~\cite{li2026spvc} & 31.53 / 22.13 & 0.541 / 0.742 & \colorbox{cvprBestResult}{\textbf{0.0264}} / 0.0187 & 41.68 / 28.72 & 590.8 / 378.6 \\
    \midrule
    Ours & \colorbox{cvprBestResult}{\textbf{24.39}} / 12.10 & \colorbox{cvprBestResult}{\textbf{0.624}} / 0.824 & \colorbox{cvprSecondResult}{0.0268} / 0.0186 & \colorbox{cvprBestResult}{\textbf{20.73}} / \colorbox{cvprBestResult}{\textbf{14.02}} & \colorbox{cvprBestResult}{\textbf{346.4}} / \colorbox{cvprBestResult}{\textbf{159.6}} \\
    \bottomrule
  \end{tabular*}
\end{table*}
\begin{table*}[!t]
\begin{minipage}[t]{0.49\textwidth}
  \caption{\textbf{Quantitative evaluation of vehicle-body harmonization.} Our method outperforms all baselines in perceptual similarity and vehicle appearance fidelity.}

  \label{tab:body_results}
  \centering
  \small
  \setlength{\tabcolsep}{1.5pt}
  \begin{tabular}{@{}lcccc}
    \toprule
    Method & PSNR-B$\uparrow$ & SSIM-B$\uparrow$ & LPIPS-B$\downarrow$ & DINO-B$\uparrow$ \\
    \midrule
    Naive Insertion & 14.70 & 0.286 & 0.382 & 0.717 \\
    Difix~\cite{wu2025difix3d} & 14.63 & 0.277 & 0.373 & 0.713 \\
    R3D2~\cite{ljungbergh2025r3d2} & \cellcolor{cvprSecondResult}15.54 & \cellcolor{cvprSecondResult}0.335 & \cellcolor{cvprSecondResult}0.336 & 0.723 \\
    DiffHarmonizer~\cite{zhang2026diffusionharmonizer} & 15.13 & 0.308 & 0.355 & \cellcolor{cvprSecondResult}0.729 \\
    DiffRenderer~\cite{liang2025diffusionrenderer} & 14.15 & 0.267 & 0.414 & 0.704 \\
    GPS-Diffusion~\cite{zhao2025gpsdiffusion} & 14.80 & 0.286 & 0.370 & 0.720 \\
    SPVC~\cite{li2026spvc} & 15.39 & 0.328 & 0.405 & 0.635 \\
    \midrule
    Ours & \cellcolor{cvprBestResult}\textbf{17.18} & \cellcolor{cvprBestResult}\textbf{0.429} & \cellcolor{cvprBestResult}\textbf{0.281} & \cellcolor{cvprBestResult}\textbf{0.746} \\
    \bottomrule
  \end{tabular}
\end{minipage}\hfill
\begin{minipage}[t]{0.49\textwidth}
  \caption{\textbf{Quantitative evaluation of cast-shadow generation.} Our method produces more faithful shadow appearance (lower RMSE) and more accurate shadow shapes (better IoU and BER).}

  \label{tab:shadow_results}
  \centering
  \small
  \setlength{\tabcolsep}{1.5pt}
  \begin{tabular}{@{}lcccc}
    \toprule
    Method & RMSE-S$\downarrow$ & RMSE-BS$\downarrow$ & IoU-S$\uparrow$ & BER-S$\downarrow$ \\
    \midrule
    Naive Insertion & 45.43 & 47.02 & 0.015 & 49.20 \\
    Difix~\cite{wu2025difix3d} & 41.94 & 45.90 & 0.028 & 48.36 \\
    R3D2~\cite{ljungbergh2025r3d2} & 27.17 & \cellcolor{cvprSecondResult}39.20 & 0.371 & 26.25 \\
    DiffHarmonizer~\cite{zhang2026diffusionharmonizer} & \cellcolor{cvprSecondResult}24.51 & 41.53 & \cellcolor{cvprSecondResult}0.428 & \cellcolor{cvprSecondResult}20.82 \\
    DiffRenderer~\cite{liang2025diffusionrenderer} & 29.74 & 47.34 & 0.211 & 30.71 \\
    GPS-Diffusion~\cite{zhao2025gpsdiffusion} & 32.30 & 44.24 & 0.275 & 30.79 \\
    SPVC~\cite{li2026spvc} & 26.67 & 41.91 & 0.371 & 23.28 \\
    \midrule
    Ours & \cellcolor{cvprBestResult}\textbf{22.18} & \cellcolor{cvprBestResult}\textbf{33.88} & \cellcolor{cvprBestResult}\textbf{0.522} & \cellcolor{cvprBestResult}\textbf{16.20} \\
    \bottomrule
  \end{tabular}
\end{minipage}
\end{table*}
\begin{figure*}[!t]
  \centering
  \includegraphics[width=\textwidth]{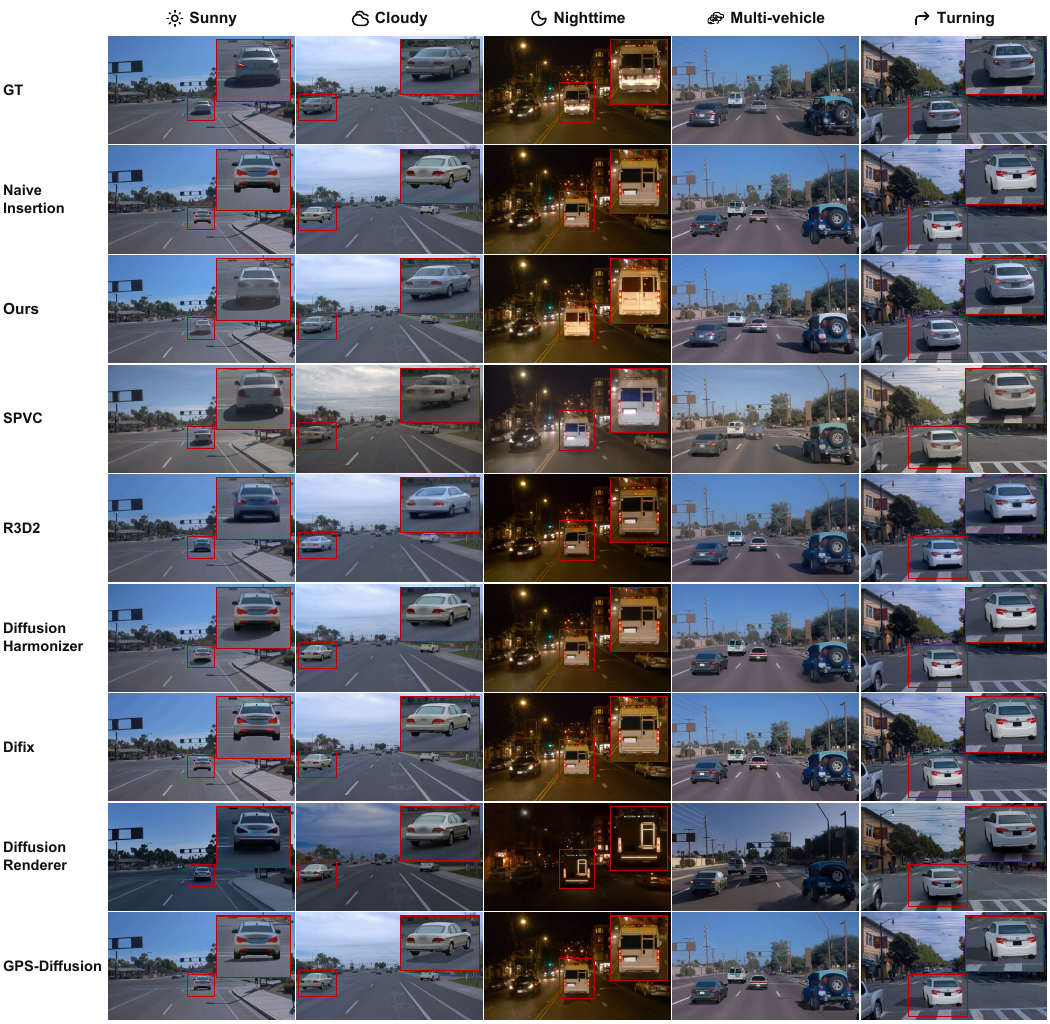}

  \caption{\textbf{Qualitative comparison across sunny, cloudy, nighttime, multi-vehicle, and turning scenes.} Our method produces scene-consistent vehicle shading and more natural harmonization with the original scenes, exhibiting corresponding variations under different lighting conditions such as sunny, cloudy, and nighttime. The enlarged views highlight these differences under varied lighting conditions.}

  \label{fig:qualitative_comparison}
\end{figure*}

\subsection{Identity-Preserving Harmonization}
\label{sec:illumination_generation}
\label{sec:region_identity}

As shown in Fig.~\ref{fig:method}(c), we combine scene supervision from $Y$ with asset identity supervision from $R$ to harmonize lighting while preserving the appearance of inserted vehicles.

\noindent\textbf{Region-balanced supervision.}
To prevent background dominance, we balance errors across vehicle bodies, surrounding edits, and background.
Let $B$ be the visible vehicle masks and $U=\max(M,B)$ the combined editing area.
We define the region masks as $B$, $U-B$, $\mathbf{1}-U$, and downsample each to a latent mask $\widetilde M$, where $\mathbf{1}$ denotes the all-ones mask.
The VAE encoder $\mathcal E$ maps the target video $Y$ to a clean latent $x_0$.
We interpolate $x_0$ with standard Gaussian noise $\epsilon$ to obtain
$x_t=(1-t)x_0+t\epsilon$ at noise level $t\in[0,1]$.
Conditioned on $(R,M,\mathcal H)$, the model predicts the flow velocity
$v_\Theta(x_t,t;R,M,\mathcal H)$, where $\Theta$ denotes the trainable parameters.
Then, we define the regional loss $\mathcal L_{\mathrm{reg}}$ as a weighted average of velocity errors:
\begin{equation}
\mathcal L_{\mathrm{reg}}
=\frac{\sum_{\widetilde M\in\mathcal M_+}\lambda(\widetilde M)\,
\operatorname{MSE}_{\widetilde M}(v_\Theta,\epsilon-x_0)}
{\sum_{\widetilde M\in\mathcal M_+}\lambda(\widetilde M)},
\label{eq:region_loss}
\end{equation}
where $\mathcal M_+$ is the set of nonempty latent masks and $\lambda(\widetilde M)$ controls the contribution of each region.

\noindent\textbf{Asset identity consistency.}
To evaluate vehicle identity during training, we estimate the denoising latent as
$\widehat x_0=x_t-t v_\Theta$ and decode it into a video
$\widehat Y_0=\mathcal D(\widehat x_0)$, where $\mathcal D$ is the VAE decoder.
On a sampled valid frame, we crop corresponding vehicles from $\widehat Y_0$
and the registered video $R$ using identical body masks.
A frozen DINOv2 encoder~\cite{oquab2024dinov2} extracts patch features
$f_{i,p}$ and $\bar f_{i,p}$ from the predicted and registered vehicles, where $i$ indexes vehicles and $p$ indexes extracted patches.
Hence, the identity loss $\mathcal L_{\mathrm{id}}$ averages their
body-weighted cosine distances equally across the $N$ inserted vehicles:
\begin{equation}
\mathcal L_{\mathrm{id}}
=\frac{1}{N}\sum_{i=1}^{N}
\frac{\sum_p w_{i,p}\left[1-\cos(f_{i,p},\bar f_{i,p})\right]}
{\sum_p w_{i,p}},
\label{eq:identity_loss}
\end{equation}
where $w_{i,p}$ is a weight factor
for each inserted vehicle.

Finally, we jointly optimize harmonization and identity preservation through
\begin{equation}
\mathcal L
=\mathbb E\!\left[
    w(t)\mathcal L_{\mathrm{reg}}
    +\lambda g(t)\mathcal L_{\mathrm{id}}
\right],
\label{eq:full_objective}
\end{equation}
where $w(t)$ is the backbone's timestep weight and $\lambda$
controls identity supervision.
To reduce supervision on unreliable denoising video,
we denote $g(t)$ to decrease linearly with noise level within a specified interval.
We train only the VACE branch and Lighting Conditioning modules under the supervision of Identity-Preserving Harmonization, while keeping all other components frozen.
At inference, we denoise Gaussian noise or a noisy latent of $R$ conditioned on $(R,M,\mathcal H)$ and decode the result with the VAE to obtain $\widehat Y$.

\section{Experiments}
\label{sec:experiments}

\raggedbottom

We evaluate our method in terms of visual quality within edited regions and across full frames, vehicle-body harmonization, and cast-shadow generation. Our evaluation spans diverse lighting conditions and driving scenarios. Qualitative comparisons further illustrate our method's performance in vehicle replacement and insertion. Downstream detection and ablation studies assess its impact on perception and the contributions of individual components.

\subsection{ShadowFiend-Bench and Evaluation Protocol}
\label{sec:experimental_setup}

\noindent\textbf{Data and splits.}
ShadowFiend-Bench contains 613 clips from 180 Waymo Open Dataset scenes~\cite{sun2020waymo}, with 577 reconstructed vehicle assets. Training and validation use 158 scenes (532 clips, including 68 horizontal-flip augmentations) and 22 scenes (81 clips, 134 vehicle instances), respectively. Every validation target is evaluated. Training clips contain 29 frames at $832\times480$ resolution and 10~fps. Clips are annotated by lighting (sunny, cloudy, nighttime) and driving scenario (turning, multi-vehicle). This benchmark facilitates systematic evaluation of vehicle illumination harmonization and cast-shadow generation.

\begin{table}[t]
  \centering
  \small
  \setlength{\tabcolsep}{3pt}
  \caption{\textbf{Quantitative evaluation of downstream detection.}
  Our method improves vehicle detection (higher AP$_{50:95}$) and preserves detector agreement with real footage (higher IoU).}
  \label{tab:downstream_detection}
  \begin{tabular*}{\linewidth}{@{\extracolsep{\fill}}lcc@{}}
    \toprule
    Method & GT AP$_{50:95}$ $\uparrow$ & Origin IoU $\uparrow$ \\
    \midrule
    Naive Insertion & 72.63 & 87.04 \\
    Difix~\cite{wu2025difix3d} & 73.41 & 87.29 \\
    R3D2~\cite{ljungbergh2025r3d2}
      & \cellcolor{cvprSecondResult}73.75
      & \cellcolor{cvprSecondResult}87.52 \\
    DiffusionHarmonizer~\cite{zhang2026diffusionharmonizer}
      & 73.28 & 87.27 \\
    DiffusionRenderer~\cite{liang2025diffusionrenderer}
      & 72.27 & 86.57 \\
    GPS-Diffusion~\cite{zhao2025gpsdiffusion}
      & 72.96 & 87.22 \\
    SPVC~\cite{li2026spvc} & 62.01 & 79.23 \\
    \midrule
    Ours
      & \cellcolor{cvprBestResult}\textbf{81.78}
      & \cellcolor{cvprBestResult}\textbf{91.30} \\
    \midrule
    Video origin (reference) & 92.38 & 100.00 \\
    \bottomrule
  \end{tabular*}
\end{table}

\begin{table}[t]
  \centering
  \small
  \setlength{\tabcolsep}{3pt}
  \caption{\textbf{User study of vehicle insertion realism.} B--W denotes the difference between Best and Worst votes. Our method receives the most Best votes with no Worst selections.}
  \label{tab:user_study}
  \begin{tabular*}{\linewidth}{@{\extracolsep{\fill}}lccc@{}}
    \toprule
    Method & Best $\uparrow$ & Worst $\downarrow$ & B--W $\uparrow$ \\
    \midrule
    Difix~\cite{wu2025difix3d}
    & 1 & 27 & $-26$ \\

    R3D2~\cite{ljungbergh2025r3d2}
    & 4 & \cellcolor{cvprSecondResult}4
    & \cellcolor{cvprSecondResult}0 \\

    DiffusionHarmonizer~\cite{zhang2026diffusionharmonizer}
    & 3 & \cellcolor{cvprSecondResult}4 & $-1$ \\

    DiffusionRenderer~\cite{liang2025diffusionrenderer}
    & 5 & 13 & $-8$ \\

    GPS-Diffusion~\cite{zhao2025gpsdiffusion}
    & 0 & 28 & $-28$ \\

    SPVC~\cite{li2026spvc}
    & \cellcolor{cvprSecondResult}6 & 9 & $-3$ \\
    \midrule
    Ours
    & \cellcolor{cvprBestResult}\textbf{72}
    & \cellcolor{cvprBestResult}\textbf{0}
    & \cellcolor{cvprBestResult}$\mathbf{+72}$ \\
    \bottomrule
  \end{tabular*}
\end{table}

\begin{table}[t]
  \centering
  \small
  \setlength{\tabcolsep}{1.5pt}

  \caption{\textbf{Quantitative ablation on the edited region.} Our method achieves the most faithful harmonization (better RMSE and SSIM) and the most realistic visual distribution (lower FID/FVD).}
  \label{tab:ablation_edit_results}
  \begin{tabular*}{\linewidth}{@{\extracolsep{\fill}}lccccc@{}}
    \toprule
    Method & RMSE-E $\downarrow$ & SSIM-E $\uparrow$ & Warp-E $\downarrow$ & FID-E $\downarrow$ & FVD-E $\downarrow$ \\
    \midrule
    VACE~\cite{jiang2025vace} & 24.48 & 0.603 & \cellcolor{cvprBestResult}\textbf{0.0264} & \cellcolor{cvprSecondResult}21.39 & 349.0 \\
    w/o HDR & 26.28 & 0.599 & 0.0281 & 21.65 & \cellcolor{cvprSecondResult}348.7 \\
    w/o DINO & \cellcolor{cvprSecondResult}24.40 & \cellcolor{cvprSecondResult}0.605 & 0.0270 & 21.48 & 366.0 \\
    \midrule
    Ours & \cellcolor{cvprBestResult}\textbf{24.39} & \cellcolor{cvprBestResult}\textbf{0.624} & \cellcolor{cvprSecondResult}0.0268 & \cellcolor{cvprBestResult}\textbf{20.73} & \cellcolor{cvprBestResult}\textbf{346.4} \\
    \bottomrule
  \end{tabular*}
\end{table}
\begin{table*}[!t]
\begin{minipage}[t]{0.49\textwidth}
  \caption{\textbf{Quantitative ablation of vehicle-body harmonization.} Our method best preserves vehicle appearance to real vehicles.}

  \label{tab:ablation_body_results}
  \centering
  \small
  \setlength{\tabcolsep}{6pt}
  \begin{tabular}{@{}lcccc}
    \toprule
    Method & PSNR-B$\uparrow$ & SSIM-B$\uparrow$ & LPIPS-B$\downarrow$ & DINO-B$\uparrow$ \\
    \midrule
    VACE~\cite{jiang2025vace} & 16.84 & 0.374 & 0.307 & 0.690 \\
    w/o HDR & 16.79 & 0.386 & 0.297 & \cellcolor{cvprSecondResult}0.730 \\
    w/o DINO & \cellcolor{cvprSecondResult}17.06 & \cellcolor{cvprSecondResult}0.392 & \cellcolor{cvprSecondResult}0.295 & 0.716 \\
    \midrule
    Ours & \cellcolor{cvprBestResult}\textbf{17.18} & \cellcolor{cvprBestResult}\textbf{0.429} & \cellcolor{cvprBestResult}\textbf{0.281} & \cellcolor{cvprBestResult}\textbf{0.746} \\
    \bottomrule
  \end{tabular}
\end{minipage}\hfill
\begin{minipage}[t]{0.49\textwidth}

  \caption{\textbf{Quantitative ablation of cast-shadow generation.} Our method most faithfully reproduces shadow appearance.}

  \label{tab:ablation_shadow_results}
  \centering
  \small
  \setlength{\tabcolsep}{7pt}
  \begin{tabular}{@{}lcccc}
    \toprule
    Method & RMSE-S$\downarrow$ & RMSE-BS$\downarrow$ & IoU-S$\uparrow$ & BER-S$\downarrow$ \\
    \midrule
    VACE~\cite{jiang2025vace} & 23.80 & 35.58 & 0.488 & 19.07 \\
    w/o HDR & 26.92 & 37.83 & 0.464 & 19.92 \\
    w/o DINO & \cellcolor{cvprSecondResult}22.38 & \cellcolor{cvprSecondResult}34.70 & \cellcolor{cvprBestResult}\textbf{0.533} & \cellcolor{cvprBestResult}\textbf{15.90} \\
    \midrule
    Ours & \cellcolor{cvprBestResult}\textbf{22.18} & \cellcolor{cvprBestResult}\textbf{33.88} & \cellcolor{cvprSecondResult}0.522 & \cellcolor{cvprSecondResult}16.20 \\
    \bottomrule
  \end{tabular}
\end{minipage}
\end{table*}

\noindent\textbf{Evaluation protocol.}
We consider two vehicle-editing tasks: replacement substitutes an existing vehicle with a single-view reconstructed asset, while insertion adds a vehicle to a scene that contains none. Quantitative evaluation uses replacement against the original videos as ground truth (GT), since insertion lacks real-video counterparts. For each selected vehicle, we reconstruct a 3D asset with Hunyuan3D~\cite{tencent2025hunyuan3d25}; paired samples for insertion and illumination harmonization follow Sec.~\ref{sec:asset_registration}. Shadow references are extracted from real videos with ViShadow~\cite{vishadow2024} and manually reviewed. All methods share references, evaluation regions, feature extractors, and aggregation rules.

\noindent\textbf{Evaluation metrics.}
We evaluate three aspects:
(1) \emph{Overall video quality}: On all 81 validation clips, RMSE and SSIM~\cite{wang2004ssim} measure reconstruction quality, FID~\cite{heusel2017fid,szegedy2016inception} and FVD~\cite{unterthiner2018fvd} distributional realism, and warping error~\cite{lai2018blind} (Warp) temporal consistency, each on the rectangular edited region (suffix E) and full frame (G). FID/FVD use features pooled across the evaluation set, with fixed E crops and full frames. Warp compares generated and GT temporal residuals using RAFT~\cite{teed2020raft} flow estimated from real videos to align adjacent frames.
(2) \emph{Vehicle appearance}: On the same clips, we compare per-vehicle crops against real-video references using PSNR, SSIM, LPIPS~\cite{zhang2018lpips}, and DINOv2 feature similarity~\cite{oquab2024dinov2}, with suffix B denoting vehicle-body metrics. Scores are averaged over time and then equally across vehicles, and reflect geometry and texture differences as well as illumination.
(3) \emph{Cast shadows}: On the 31 sunny validation clips, RMSE-S and RMSE-BS measure RGB agreement within reference shadows (S) and the body--shadow union (BS), respectively. IoU-S and balanced error rate (BER-S) measure shadow shape by comparing ViShadow predictions on each output against reviewed reference masks, and thus include detector error. BER averages false-positive and false-negative rates. Further data process and evaluation metric details appear in the Supplement.

\subsection{Training Details and Baselines}
\label{sec:training_baselines}

\textbf{Training details.}
Our model is initialized from Wan2.1-VACE-14B~\cite{wan2025,jiang2025vace}. The pretrained Wan backbone, video VAE, and text encoder remain frozen throughout training; learning is restricted to the VACE branch together with the proposed illumination encoding and injection modules. Illumination is represented by $128\times256$ HDR environment maps estimated with LuxDiT~\cite{liang2025luxdit}, which condition eight backbone layers. Optimization is performed on eight NVIDIA A800 80GB GPUs with BF16 precision and DeepSpeed ZeRO-2~\cite{rajbhandari2020deepspeed}; each GPU processes one clip, yielding a global batch size of eight, and training runs for ten epochs, corresponding to 670 optimization steps in total. Further optimization details are provided in the Supplement.

\noindent\textbf{Baselines.}
We compare against seven baselines: Naive Insertion, Difix~\cite{wu2025difix3d}, R3D2~\cite{ljungbergh2025r3d2}, DiffusionHarmonizer~\cite{zhang2026diffusionharmonizer}, DiffusionRenderer~\cite{liang2025diffusionrenderer}, GPS-Diffusion~\cite{zhao2025gpsdiffusion}, and SPVC~\cite{li2026spvc}, where Naive Insertion denotes the raw composite of the reconstructed asset prior to harmonization. All eight methods follow the evaluation protocol in Sec.~\ref{sec:experimental_setup}.

\subsection{Qualitative Comparison}
\label{sec:qualitative_results}

\begin{figure}[t]
  \centering
  \includegraphics[width=\linewidth]{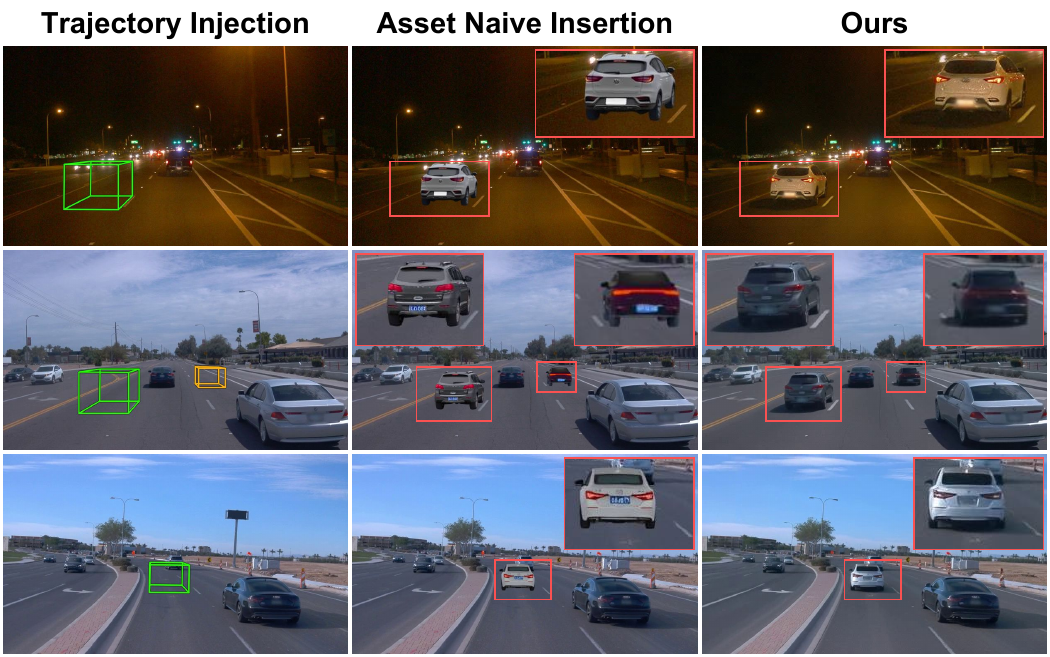}

  \caption{\textbf{Qualitative evaluation of vehicle insertion in unseen scenes.} Our method adjusts the inserted vehicle assets to the scene illumination and generates realistic shadows.}
  \label{fig:qualitative_insertion}
\end{figure}

Our method improves visual consistency between the edited vehicles and their surroundings across the lighting conditions in \cref{fig:qualitative_comparison}. Vehicles appear more naturally grounded in the sunny and turning examples, while body shading better matches the environment in cloudy and nighttime scenes. Several baselines instead retain flat asset shading or alter the overall scene brightness.
\cref{fig:qualitative_insertion} further demonstrates insertion at user-specified locations. The nighttime vehicle takes on the warm illumination of nearby streetlights, while the daytime examples exhibit shading and ground shadows that integrate the assets into the road scene. The two-vehicle example also illustrates harmonization of multiple inserted assets within the same scene.

\subsection{Quantitative Evaluation}
\label{sec:quantitative_results}

\noindent\textbf{Overall Quality.}
We quantitatively compare edited-region and full-frame video quality in \cref{tab:overall_results}. Our method achieves the lowest RMSE and the highest SSIM in edited region, together with the lowest FID and FVD in both regions, demonstrating more faithful local structure and closer agreement with the visual distribution of real footage. The edited-region warping error ranks second, indicating competitive temporal consistency alongside these improvements in visual fidelity.

\noindent\textbf{Vehicle-Body Harmonization.}
We evaluate the appearance of inserted vehicles against their real-video references in \cref{tab:body_results}. Our method ranks first on all four metrics, producing more faithful vehicle appearance (higher PSNR-B and SSIM-B) and greater perceptual and feature similarity (lower LPIPS-B and higher DINO-B). These complementary results show that our method adjusts illumination while maintaining realistic vehicle appearance.

\noindent\textbf{Cast-Shadow Generation.}
We assess the appearance and shape of generated shadows on the sunny subset in \cref{tab:shadow_results}. Our method outperforms all baselines on all four shadow metrics, achieving closer appearance agreement within shadows (lower RMSE-S) and more accurate spatial coverage (higher IoU-S and lower BER-S). Together, these results demonstrate the performance of our method for more coherent synthesis of vehicles and their ground shadows.

\noindent\textbf{Downstream Perception.}
We evaluate the effect of vehicle editing on downstream detection in \cref{tab:downstream_detection}.
We use a D-FINE-L detector~\cite{peng2025dfine} that refines bounding-box predictions through fine-grained distributions, trained from scratch on real Waymo images and frozen for evaluation. Our method achieves the highest GT AP$_{50:95}$ and Origin IoU among all editing baselines.
The former reflects more accurate vehicle localization of our method, while the latter shows closer agreement with detector responses on real footage.

\noindent\textbf{User Study.}
Numerical metrics cannot fully capture the perceptual realism of the generated videos.
To this end, we conduct a best--worst user study with 19 participants on five driving scenes spanning sunny, cloudy, nighttime, multi-vehicle, and turning conditions. For each scene, participants view a background reference without the inserted vehicles and compare anonymous videos from seven methods. Each participant selects the most and least realistic results, judging vehicle appearance, scene integration, and temporal consistency.
Our method achieves the highest B-W score and receives no Worst votes (\cref{tab:user_study}). Study results indicate a significant overall preference for our method's realism on the evaluated scenes. Further details on the study setup and scene selection are provided in the Supplement.

\subsection{Ablation Studies}
\label{sec:ablation_studies}

\begin{figure}[!t]
  \centering
  \includegraphics[width=\linewidth]{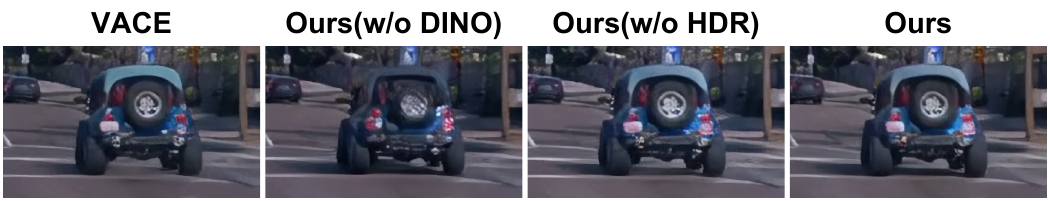}

  \caption{\textbf{Qualitative ablation on the same vehicle crop.} Our method generates the most realistic shadow while best preserving the original vehicle’s appearance.}

  \label{fig:qualitative_ablation}
\end{figure}

\noindent\textbf{Ablation setup.}
We compare the full model of our method against three configurations: \emph{VACE} fine-tuning trained with original objective, \emph{w/o HDR} without lighting conditioning, and \emph{w/o DINO} without identity-preserving harmonization.

\noindent\textbf{Ablation evaluation.}
The full model of our method achieves the best visual fidelity and distributional agreement in the edited region, with second-best temporal consistency (\cref{tab:ablation_edit_results}).
Furthermore, \cref{tab:ablation_body_results} shows that removing either lighting conditioning or identity-preserving harmonization module degrades vehicle-body harmonization. For shadow generation, removing lighting conditioning module reduces shadow-shape accuracy with lower IoU and higher BER, while the full model achieves the lowest RMSE (\cref{tab:ablation_shadow_results}).
The qualitative comparison in \cref{fig:qualitative_ablation} complements these findings. The full model retains a more coherent rear-body structure while adapting vehicle shading to the scene, illustrating the complementary roles of these two modules.

\section{Conclusion and Limitations}
\label{sec:conclusion}

In this work, we present ShadowFiend, which conditions a video diffusion model on HDR lighting tokens estimated from source videos to insert vehicles with shading and cast shadows consistent with the scene. Our work has three limitations. First, illumination estimation relies on LuxDiT~\cite{liang2025luxdit}, whose global estimates become inaccurate in extreme conditions, and the errors propagate into the harmonized shading and shadows. Second, our gains are established on perceptual metrics only, without reconstructing the edited scenes back into geometry-based representations. Third, we harmonize object-level lighting and shadows within pre-recorded scenes only, leaving the global illumination itself beyond control. We leave these three problems to future work.

\section*{LLM Usage Statement}

The road surface in the teaser figure (Fig. \ref{fig:teaser}) was generated with GPT-Image-2.5; the remaining content of the figure is composed of ShadowFiend. We used Claude and Codex for language revision and for clarifying the method descriptions. These tools were not used to generate the reported experimental measurements. The authors are responsible for verifying all AI-assisted content and for all scientific claims, interpretations, and final content of this paper.

{
    \small
    \bibliographystyle{ieeenat_fullname}
    \bibliography{main}
}

\clearpage
\maketitlesupplementary
\appendix

Sec.~\ref{sec:supp_data} describes data construction of our \textbf{ShadowFiend-Bench}, Sec.~\ref{sec:optimization_details} details the experimental setup, and Sec.~\ref{sec:supp_additional_results} presents further baseline comparisons and ablations.
Figure~\ref{fig:supp_user_study_interface} shows the user study interface. Figures~\ref{fig:supp_cmp1} and~\ref{fig:supp_cmp2} compare results across video frames.

\section{Details of Data Construction}
\label{sec:supp_data}

\noindent\textbf{Edit mask.}
The binary edit mask $M$ is derived from the 3D box trajectory for vehicle removal and insertion. Specifically, we project each target vehicle's 3D bounding box into the calibrated camera view and compute its axis-aligned image rectangle in each frame. Then, we expand the rectangle about its center to include the ground around the vehicle and clip it to the image. The resulting mask accompanies the registered video $R$ as an input to our \textbf{ShadowFiend}.

\begin{figure*}[t]
\centering
\includegraphics[width=\textwidth]{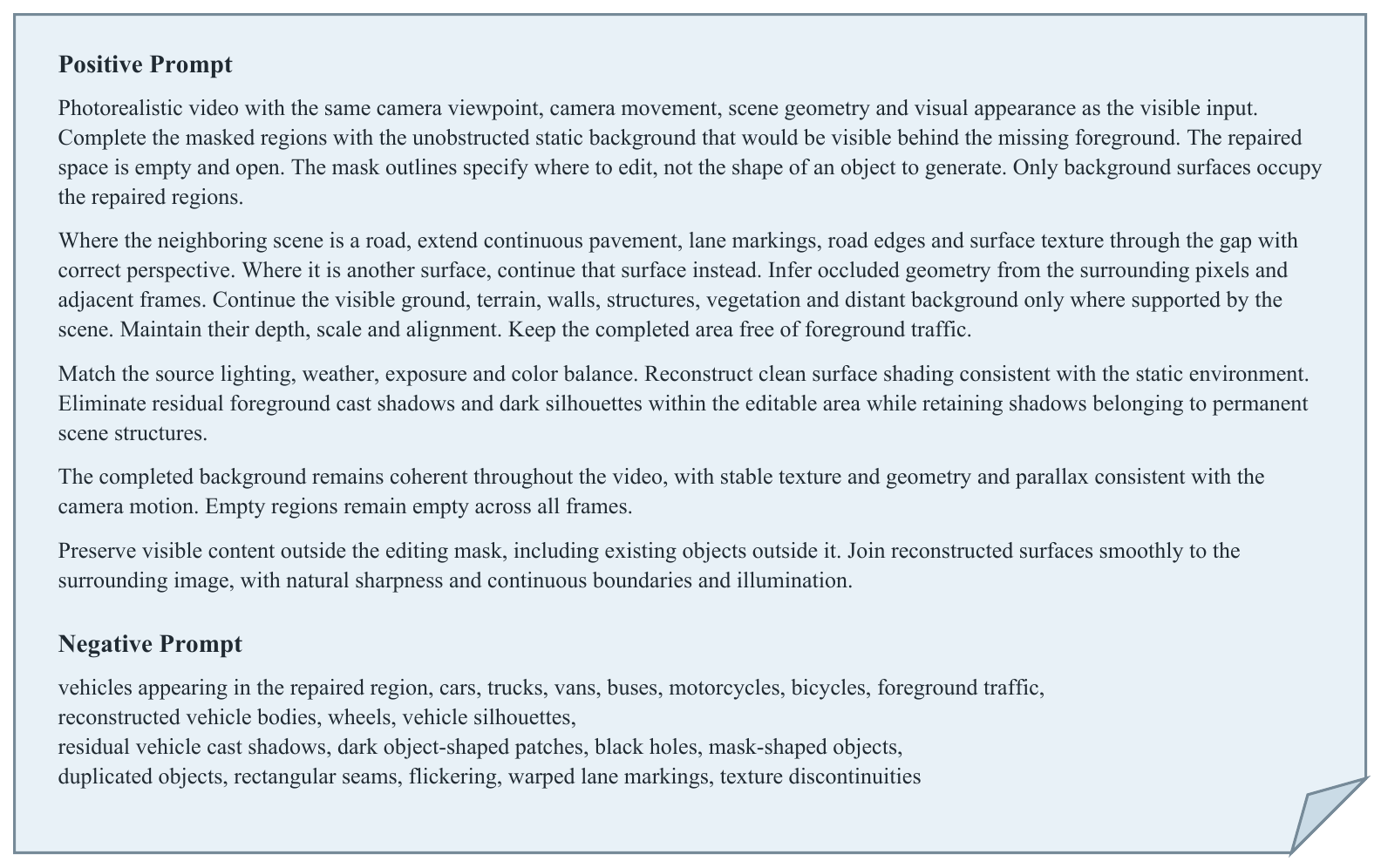}
\caption{\textbf{Prompts for Vehicle Remove \& Fix.} We use positive and negative prompts to remove the target vehicles and their cast shadows while restoring and fixing the static background.}
\label{fig:supp_removal_prompt}
\end{figure*}

\noindent\textbf{Vehicle Remove \& Fix.}
We decouple dynamic vehicles from the static scene by removing the target vehicles and restoring the background they occlude. To this end, we mask each target vehicle and its cast shadow in the source clip, then use the original Wan2.1-VACE-14B~\cite{jiang2025vace} to inpaint the masked regions and obtain the static background video $Y^{\mathrm{bg}}$ with prompt instructions. We employ 50 denoising steps with a guidance scale of 5. Fig.~\ref{fig:supp_removal_prompt} gives the detailed positive and negative prompts. We review each fixed clip for residual shadows, discontinuities in lane markings, and alterations to surrounding traffic to identify and exclude failure samples. The fixed background video $Y^{\mathrm{bg}}$ serves as the source environment, from which LuxDiT~\cite{liang2025luxdit} extracts per-frame HDR environment maps $\mathcal H$ for lighting conditioning.

\section{Details of Experimental Setup}
\label{sec:optimization_details}

\subsection{Model Settings}

\noindent\textbf{Lighting Modules.}
We set the radiance reference to $\kappa=10^4$ in Eq.~\ref{eq:hdr_representation}, ensuring consistent radiance normalization across frames.
The spatial encoder generates fine and coarse token grids of $16\times32$ and $8\times16$, respectively.
Each token has 512 channels and is augmented with incident-direction and scale embeddings.
At each spatial location, a two-layer temporal Transformer with eight attention heads models temporal dependencies across the clip.
We preserve the first temporal feature and average the remaining features in groups of four, producing eight lighting time steps for a 29-frame sample.
For each token centered at latitude $\phi$, we assign a prior weight proportional to $\cos\phi$.
The weights within each grid are normalized to sum to $0.5$, and their logarithms are added to the attention logits in Eq.~\ref{eq:lighting_attention}.
This ensures equal prior contributions from the fine and coarse grids before content-dependent attention.

\noindent\textbf{Loss Design and Optimization.}
We assign regional flow-matching weights of $1$ to vehicle body and the surrounding edit region, with a lower background weight $0.1$ to encourage seamless blending between edited and unedited regions.
The identity loss has a base weight of $0.1$, modulated by a noise-dependent gate.
This gate is set to zero for noise levels below $0.05$, decreases linearly from $1$ to $0$ over $[0.05, 0.9]$, and remains zero above $0.9$.
Identity supervision contributes negligible gradients at extremely low noise levels, so we disable it to avoid unnecessary computation.
We uniformly sample one eligible frame and resize it to $224\times224$ for feature extraction using a frozen DINOv2 encoder~\cite{oquab2024dinov2}.
Corresponding patch features from the prediction and $R$ are weighted by their vehicle-body coverage, with patches below 25\% coverage excluded.
The resulting distances are averaged equally across eligible vehicles.

We optimize using AdamW with $\beta=(0.9,0.999)$ and a weight decay of $0.01$.
Following a single warm-up step, the learning rates are fixed at $10^{-5}$ for the VACE branch and $10^{-4}$ for the lighting conditioning module.
We clip the gradient norm to $1.0$ and train for 10 epochs.

\subsection{Cast-Shadow Evaluation}
\label{sec:benchmark_details}

\noindent\textbf{Reference Masks.}
The sunny shadow evaluation subset contains 8 source scenes and 31 clips, manually selected to ensure accurate shadow extraction.
We apply ViShadow~\cite{vishadow2024} to the original videos to detect objects and their shadows across frames, which is a semi-supervised video instance framework for shadow detection.
We match the detected objects to the registered vehicles based on body locations and manually check each target's shadows frame by frame.
Then, we verify whether separated shadow regions belong to the target and use nearby frames to correct missing or incorrect regions.
For each frame, we combine the verified shadows of all target vehicles to form the reference mask $S$, which is shared across all baselines.

\noindent\textbf{Shadow Appearance and Shape.}
For RMSE-S and RMSE-BS, we dilate the masks by two pixels to allow small boundary differences, assigning overlapping pixels to the vehicle body.
For shape evaluation, we keep the original reference contours and apply ViShadow to each method's generated results separately.
We match the detected shadows to target vehicles based on body locations and treat missing detections as empty predictions.
For some baselines, unclear generated shadows can lead to errors in ViShadow detection, which also affect the reported shape metrics.

\subsection{User Study}
\label{sec:supp_user_study}

We evaluate the perceived realism of vehicle insertion through a best--worst user study with 19 participants.
The five driving scenes cover sunny, cloudy, nighttime, multi-vehicle, and turning conditions.
For each scene, participants view the background video without the inserted vehicle as a reference, alongside seven anonymous results labeled A--G.
We randomize the result order independently for each participant and scene to reduce order bias and prevent fixed associations between labels and methods.
Only the anonymous results are available for voting.

\begin{figure*}[!t]
\centering
\includegraphics[width=\textwidth]{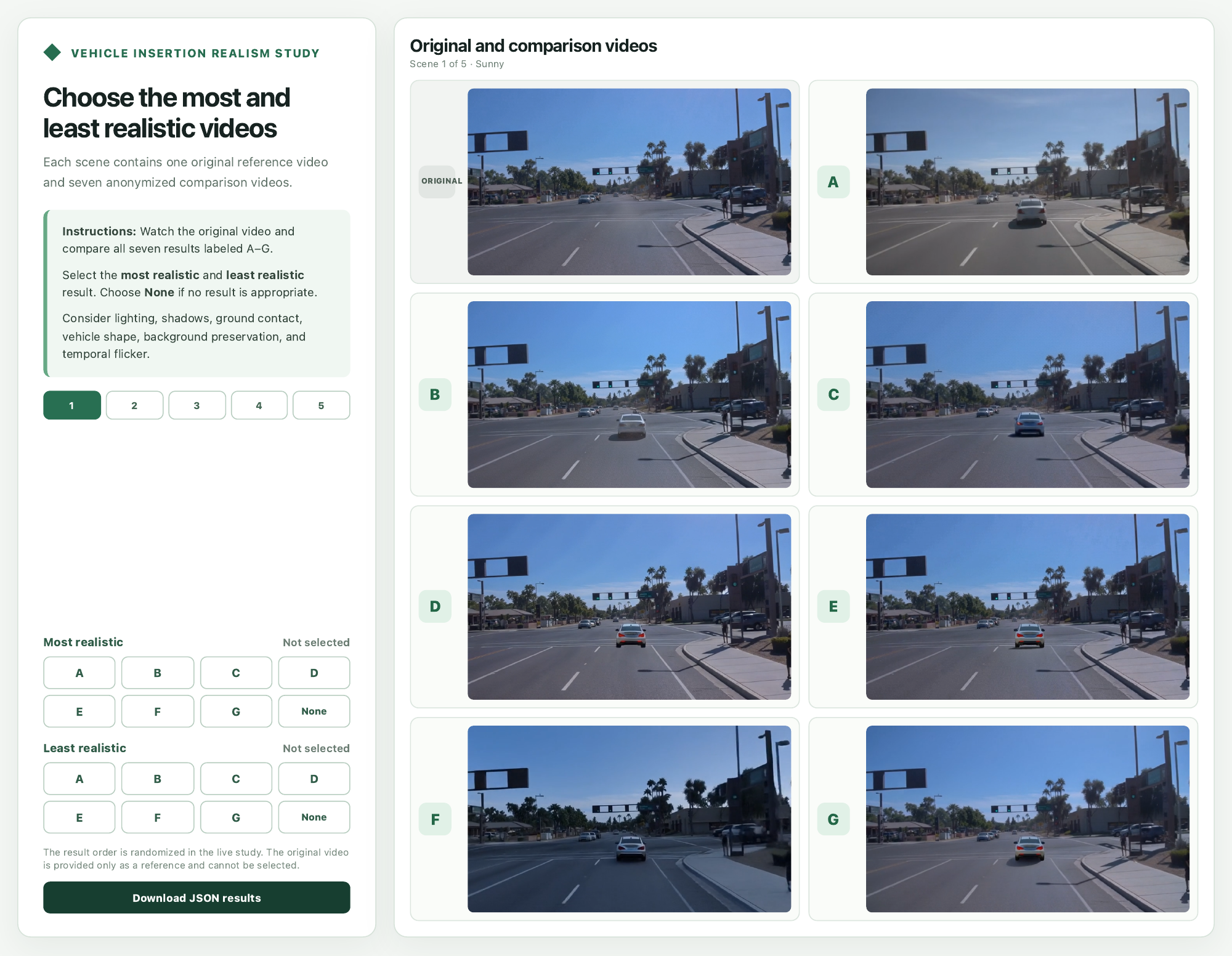}
\caption{\textbf{User Study Interface.} We show our study instructions on the left and videos on the right, including the background reference and seven anonymous method results. Participants are asked to select the most and least realistic results, with a \textquotedblleft None\textquotedblright{} option for each question.}
\label{fig:supp_user_study_interface}
\end{figure*}

For each scene, participants select the most and least realistic results, with a ``None'' option for either choice if no result meets the corresponding criterion.
They evaluate how naturally the inserted vehicle fits the scene, considering lighting, shadows, road contact, vehicle appearance and geometry, background preservation, and temporal stability.
Fig.~\ref{fig:supp_user_study_interface} shows the user study interface for the sunny scene.

\section{Additional Experimental Results}
\label{sec:supp_additional_results}

\subsection{Additional Qualitative Comparison}
\label{sec:supp_multiframe}

\begin{figure*}[!t]
\centering
\includegraphics[width=\textwidth]{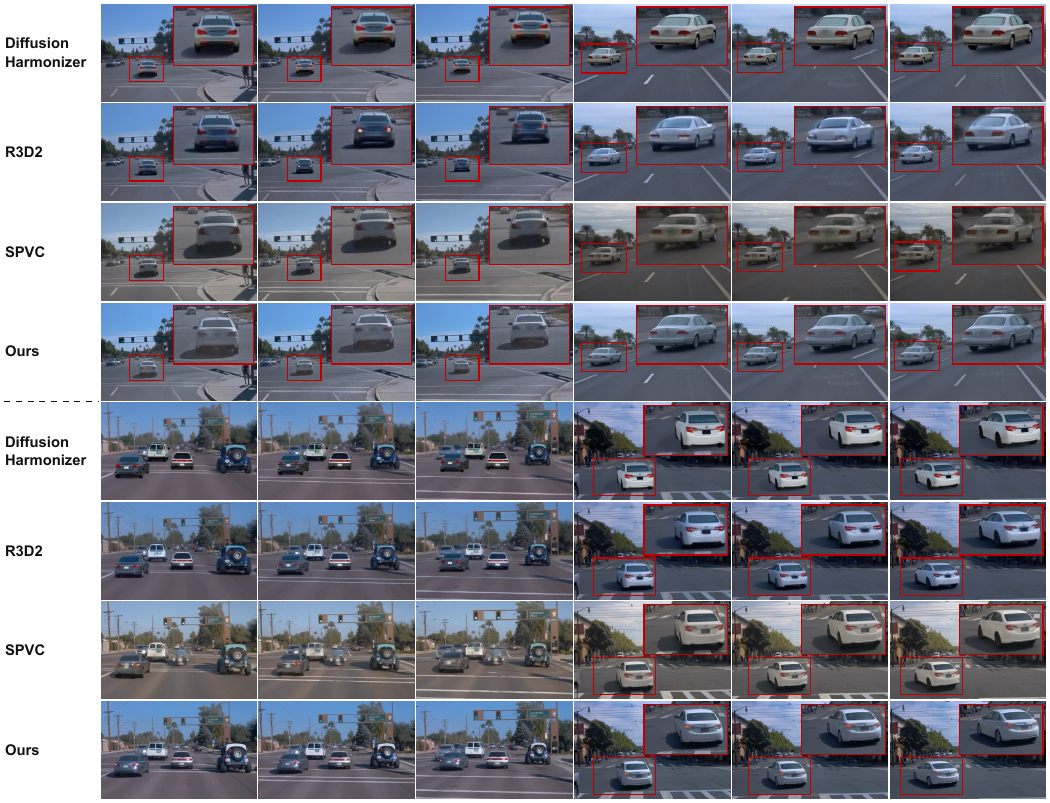}

\caption{\textbf{Additional Qualitative Comparison on different scenes (Part 1).} Each group of three columns shows three frames from the same driving clip at different time steps. Compared with other methods, ShadowFiend produces more realistic vehicle appearances, more natural lighting and shadows, and better preserves the original background while maintaining temporal consistency.}

\label{fig:supp_cmp1}
\end{figure*}

\begin{figure*}[!t]
\centering
\includegraphics[width=\textwidth]{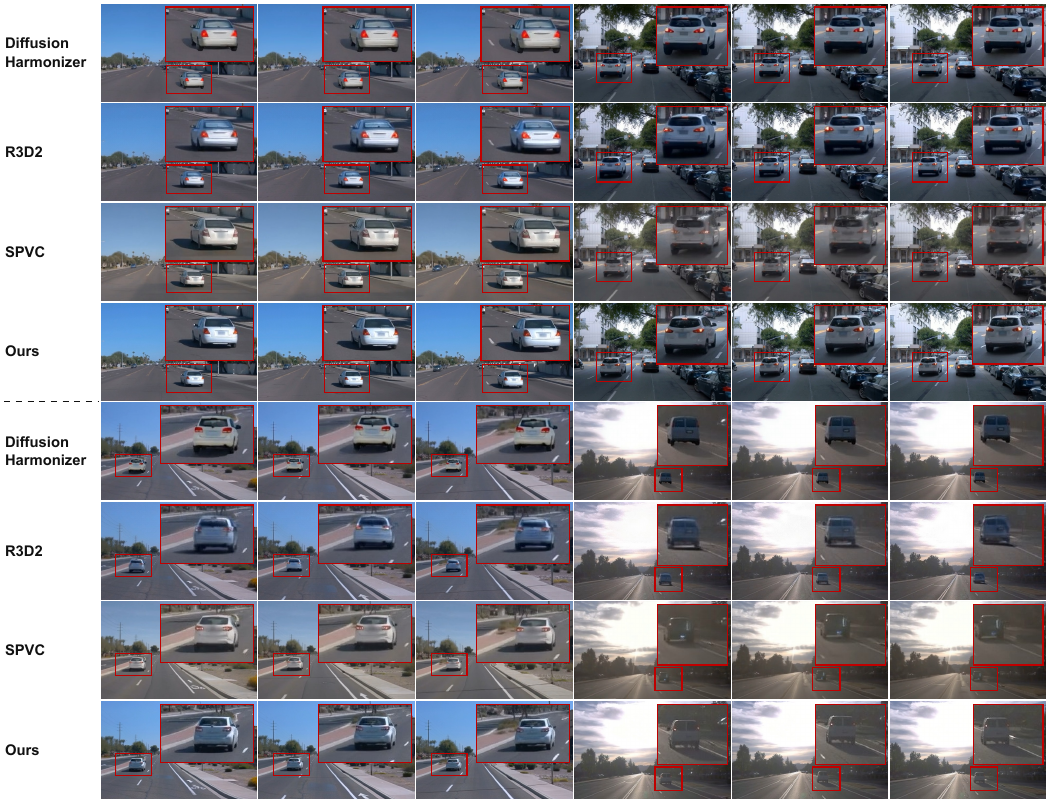}
\caption{\textbf{Additional Qualitative Comparison on different scenes (Part 2).} Each group of three columns shows three frames from the same driving clip at different time steps. Compared with other methods, ShadowFiend produces more realistic vehicle appearances, more natural lighting and shadows, and better preserves the original background while maintaining temporal consistency.}
\label{fig:supp_cmp2}
\end{figure*}

As shown in Figs.~\ref{fig:supp_cmp1} and~\ref{fig:supp_cmp2}, we provide additional qualitative comparisons with three competitive baselines, Diffusion Harmonizer, R3D2, and SPVC, which achieve relatively strong quantitative results.
To evaluate temporal consistency, we show three frames sampled at different time steps from each video.
Our ShadowFiend produces more realistic vehicle appearances, with natural lighting, consistent shadows, and better preservation of the original background across different scenes.
In contrast, DiffusionHarmonizer often generates overly smooth, artificial-looking vehicles and shadows that do not blend naturally with the scene.
R3D2 shows noticeable changes in vehicle appearance and shadow patterns across frames, leading to temporal inconsistencies.
SPVC introduces visible color and style shifts in the scene and produces blurred vehicle details.
Overall, our method achieves better visual quality and temporal consistency across diverse driving conditions.

\subsection{VLM Evaluation}
\label{sec:supp_vlm}
\begin{figure*}[!t]
\centering
\includegraphics[width=\textwidth]{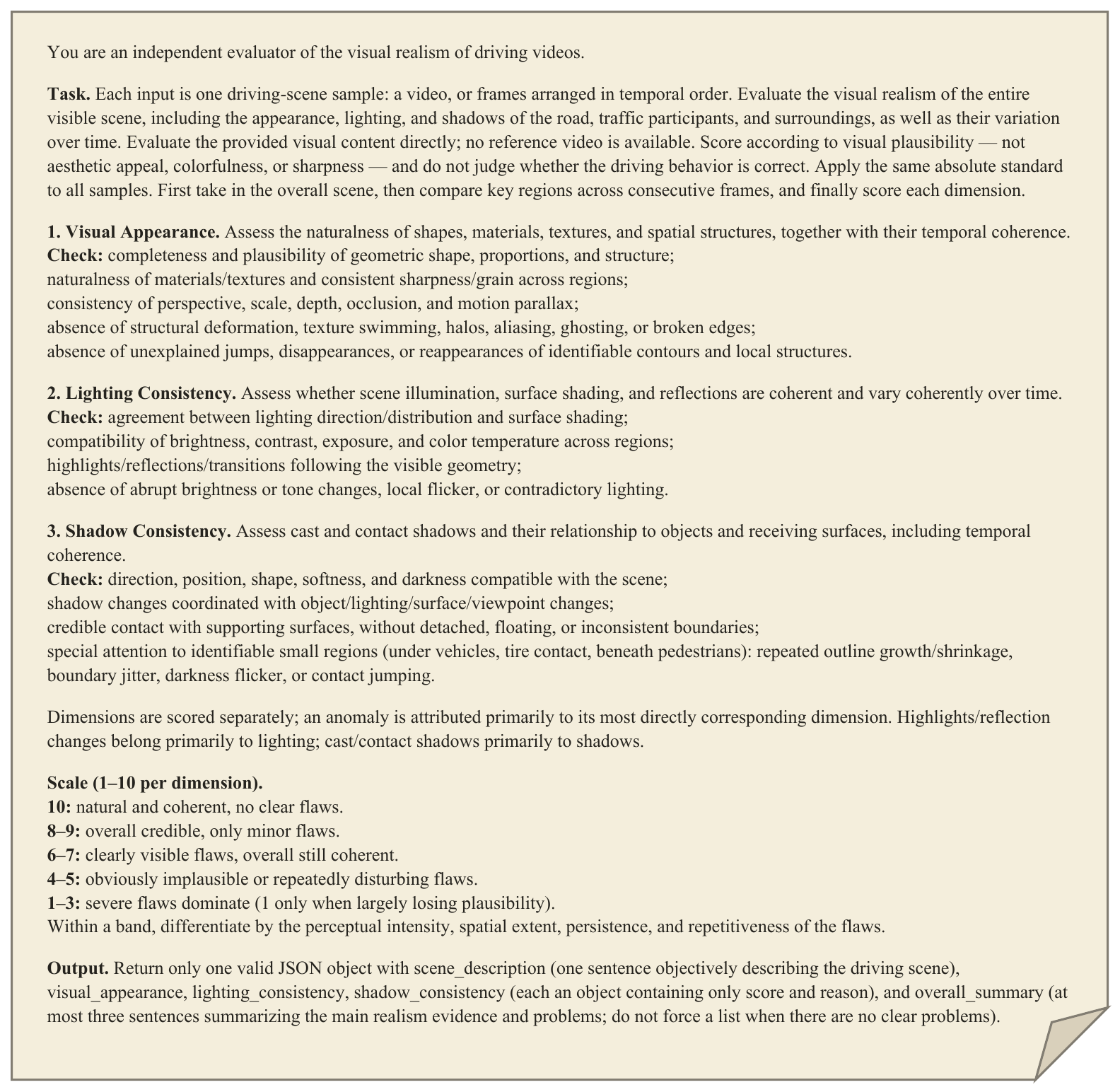}

\caption{\textbf{Prompts for VLM Evaluation.} The evaluation prompt defines the scoring criteria for visual appearance, lighting consistency, and shadow consistency. It considers both spatial realism and temporal consistency across the entire video, using a unified 1--10 scoring scale without reference videos.}

\label{fig:supp_vlm_prompt}
\end{figure*}

To further evaluate the overall realism and temporal consistency of generated videos, we use GLM-5.3 Flash as an independent evaluator on the same 81 validation samples, comparing our method with seven baselines. As shown in Fig.~\ref{fig:supp_vlm_prompt},
the evaluator assesses each generated video without a reference, focusing on three aspects: (i) visual appearance, including object geometry, textures, and temporal stability; (ii) lighting consistency, including surface shading, reflections, and illumination changes; and (iii) shadow consistency, including shadow shape, position, contact with the road, and temporal stability.
Each aspect is scored from 1 to 10 based on visual realism rather than aesthetic preferences, using the same evaluation criteria across all methods.
The overall score is calculated as the average of the three scores. All statistics are computed using unrounded scores and rounded to two decimal places for presentation.

As shown in Tab.~\ref{tab:supp_vlm}, our \textbf{ShadowFiend} achieves the best overall performance, ranking first in visual appearance, lighting consistency, and shadow consistency.
Compared with other methods, \textbf{ShadowFiend} produces more realistic vehicle appearances and maintains better consistency in lighting and shadows throughout the generated videos.
It also achieves the lowest standard deviation, indicating more consistent evaluation scores across samples.
These results further support the effectiveness of our method in generating visually realistic and temporally coherent driving videos.

\begin{table*}[!t]
\centering
\caption{\textbf{Quantitative  VLM evaluation.} Each method is evaluated on visual appearance, lighting consistency, and shadow consistency, with higher scores indicating better realism. Mean denotes the average evaluation metrics and SD is the standard deviation of overall scores.}

\label{tab:supp_vlm}
\small
\renewcommand{\arraystretch}{0.94}
\begin{tabular*}{\textwidth}{@{\extracolsep{\fill}}lccccc@{}}
\toprule
Method & Visual appearance $\uparrow$ & Lighting consistency $\uparrow$ & Shadow consistency $\uparrow$ & Mean $\uparrow$ & SD $\downarrow$ \\
\midrule
Naive Insertion & 6.37 & 7.35 & 6.07 & 6.60 & \textpm\,1.41 \\
Difix~\cite{wu2025difix3d} & 7.67 & 8.35 & 7.51 & 7.84 & \textpm\,0.71 \\
R3D2~\cite{ljungbergh2025r3d2} & \colorbox{cvprSecondResult}{8.13} & \colorbox{cvprSecondResult}{8.49} & \colorbox{cvprSecondResult}{7.82} & \colorbox{cvprSecondResult}{8.15} & \textpm\,0.42 \\
DiffusionHarmonizer~\cite{zhang2026diffusionharmonizer} & 7.62 & 8.18 & 7.38 & 7.72 & \textpm\,0.71 \\
DiffusionRenderer~\cite{liang2025diffusionrenderer} & 6.88 & 7.84 & 6.85 & 7.19 & \textpm\,0.85 \\
GPS-Diffusion~\cite{zhao2025gpsdiffusion} & 7.15 & 7.91 & 6.67 & 7.24 & \textpm\,0.94 \\
SPVC~\cite{li2026spvc} & 8.09 & 8.46 & 7.76 & 8.11 & \colorbox{cvprSecondResult}{\textpm\,0.39} \\
\midrule
Ours & \colorbox{cvprBestResult}{\textbf{8.27}} & \colorbox{cvprBestResult}{\textbf{8.57}} & \colorbox{cvprBestResult}{\textbf{7.90}} & \colorbox{cvprBestResult}{\textbf{8.25}} & \colorbox{cvprBestResult}{\textbf{\textpm\,0.35}} \\
\bottomrule
\end{tabular*}
\end{table*}

\subsection{Additional Ablation Analysis}
\label{sec:supp_multiframe_ablation}
\begin{figure*}[!t]
\centering
\includegraphics[width=0.87\textwidth]{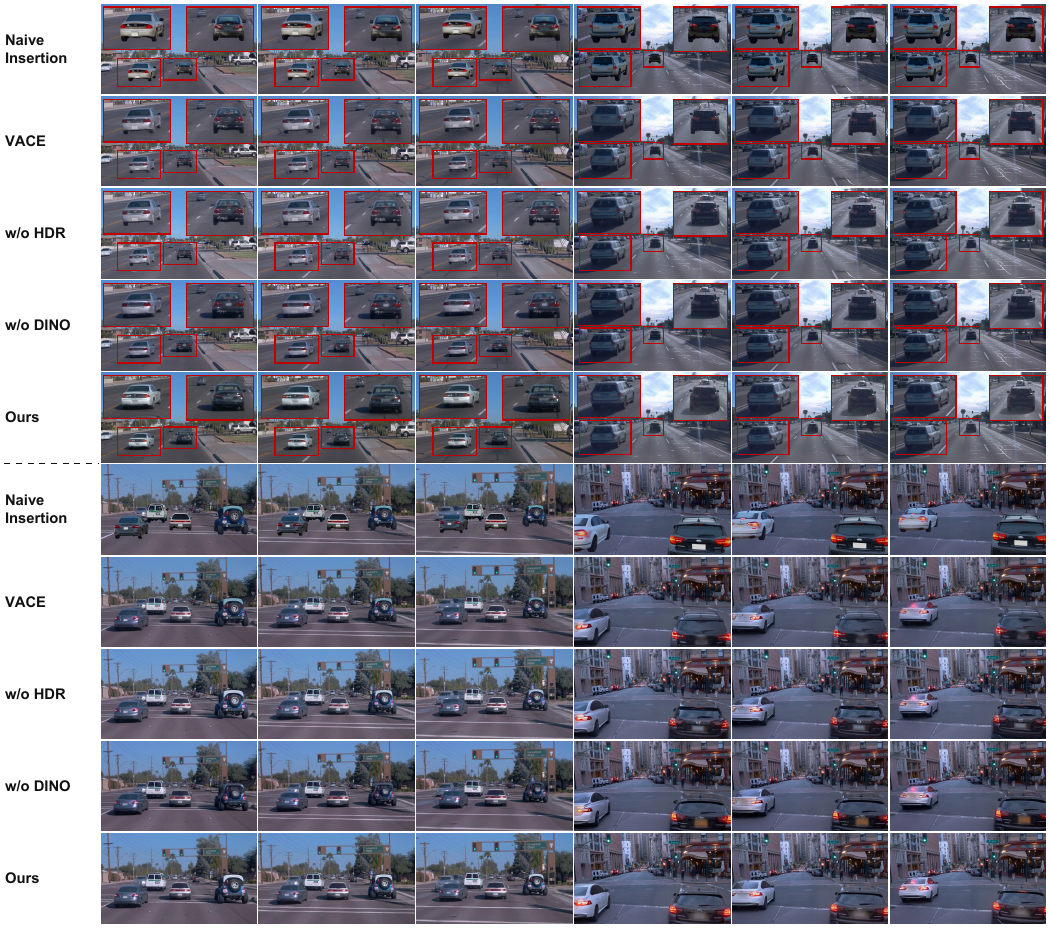}
\caption{\textbf{Additional Ablation Qualitative Comparison.} Each group of three columns shows different frames from the same driving scene. Compared with the ablated variants, the full model better preserves vehicle appearance and structural details while generating natural lighting and shadows consistent with the scene across frames.}
\label{fig:supp_mfab}
\end{figure*}

\noindent\textbf{Additional Ablation Qualitative Comparison.}
To further examine the contribution of each module, we conduct qualitative ablation comparisons using frames from different driving scenes.
We train the original VACE and two ablated variants, without Lighting Conditioning (w/o HDR) and without Identity-Preserving Harmonization (w/o DINO) on the same training set.
Moreover, we also include Naive Insertion as a reference and show three frames from each video to compare temporal consistency.
As shown in Fig.~\ref{fig:supp_mfab},
the fine-tuned VACE shows the weakest performance in vehicle appearance and shadow generation, often failing to blend the inserted vehicles naturally into the scene.
Without lighting conditioning, the generated shadows may not match the scene lighting or may be missing entirely, reducing the realism of vehicle-road interactions.
Removing identity-preserving harmonization leads to changes in vehicle shape and structural details compared with the original assets.
In contrast, our full model better preserves vehicle appearance while generating natural lighting and shadows that remain consistent across frames, resulting in more realistic and stable vehicle insertion.

\noindent\textbf{Ablation Downstream Detection.}
We further evaluate the impact of each module on downstream object detection using the same frozen D-FINE-L detector and evaluation protocol as in the main paper (Tab.~\ref{tab:downstream_detection}).
As shown in Tab.~\ref{tab:supp_detection_ablation}, our full model achieves the best performance on both GT AP$_{50:95}$ and Origin IoU among all edited methods, showing clear improvements over the original VACE.
Removing either lighting conditioning or identity-preserving harmonization reduces both metrics, with a larger drop observed when the latter is removed.
These results suggest that both modules contribute to preserving vehicle appearance and structure, improving the reliability of downstream detection.
Although a gap remains compared with the original videos, our method achieves the closest performance among the evaluated variants.

\smallskip
\noindent\begin{minipage}{\linewidth}
  \centering
  \small
  \setlength{\tabcolsep}{3pt}
  \captionof{table}{\textbf{Ablation evaluation on downstream detection.}}
  \label{tab:supp_detection_ablation}
  \begin{tabular*}{\linewidth}{@{\extracolsep{\fill}}lcc@{}}
    \toprule
    Method & GT AP$_{50:95}$ $\uparrow$ & Origin IoU $\uparrow$ \\
    \midrule
    VACE (fine-tuned)~\cite{jiang2025vace} & 76.56 & 88.56 \\
    w/o HDR & \cellcolor{cvprSecondResult}78.83 & \cellcolor{cvprSecondResult}89.49 \\
    w/o DINO & 77.92 & 89.26 \\
    \midrule
    Ours
      & \cellcolor{cvprBestResult}\textbf{81.78}
      & \cellcolor{cvprBestResult}\textbf{91.30} \\
    \midrule
    Video origin (reference) & 92.38 & 100.00 \\
    \bottomrule
  \end{tabular*}
\end{minipage}

\end{document}